\documentclass{article}
\usepackage[preprint]{neurips_2026}
\usepackage[utf8]{inputenc}
\usepackage[T1]{fontenc}
\usepackage{hyperref}
\usepackage{url}

\usepackage{booktabs}
\usepackage{amsmath}
\usepackage{amsfonts}
\usepackage{microtype}
\usepackage{xcolor}
\usepackage{graphicx}
\usepackage{xspace}

\title{Can Coding-Agent Leaderboards Tell Whether a Harness Advantage Is Model-Specific?\\An Audit of Terminal-Bench and SWE-bench}

\author{%
  Yuanyuan Tan$^1$ \quad Yingxin Jia$^1$ \quad Youwen Zhu$^1$\\
  \textbf{Weijia Han$^2$ \quad Shijin Wang$^1$ \quad Jinming He$^1$}\\
  $^1$Independent Researchers \quad $^2$University of Washington
}

\begin{document}
\maketitle

\begin{abstract}
Does a coding-agent harness help one model more than another? The answer is a difference of differences: two models, each run under two harnesses, with comparable runs in all four cells. We audit two public leaderboards and find that their public records cannot certify this comparison for any top-20 entry. On Terminal-Bench~2.0, 9 of the 17 single-model entries in the top~20 lie in a complete square, against 8 of 13 on SWE-bench Verified. None of these entries has a square whose four submissions fall within 30 days and record matching harness versions, and every per-task contrast we could inspect mixes protocols. The gaps sit in the newest entries: none of the six recent single-model Terminal-Bench top-20 entries has a square, against 9 of 11 older ones. Reusing submitted scores, five more model-harness runs on Terminal-Bench (six under stricter vendor constraints) and three on SWE-bench Verified give every single-model top-20 entry a square. A clean comparison under one protocol needs at least 28 and 20 runs. We give both designs and show how to report the task-paired uncertainty of the resulting comparisons.
\end{abstract}

\section{Introduction}
\label{sec:intro}

The top entry in our Terminal-Bench~2.0 snapshot \citep{tb2paper} is NexAU-AHE running GPT-5.5, at 84.7\%. A team choosing that pair can use its score directly. A team choosing a model for its own harness needs a different comparison: would GPT-5.5 still lead if both it and a competing model ran in that harness? A harness tuned to one model's tool-calling habits can change the answer.

Prior work has shown that the harness matters, and that it matters differently for different models. Crossed studies report swings of 10--30 points from the harness alone, and model orderings that flip when the harness changes \citep{harnessvar2026,clawswe,yao2026harnessbench,starace2026gaia,li2026rightfit}. Statistical approaches fit additive model and harness effects to leaderboard data \citep{han2026harness,ge2026agentpsychometrics}. Concurrent work finds that agent boards rank whole systems far more reliably than the models inside them, and recommends adding anchor runs \citep{hardy2026reliability}. That advice leaves a concrete question open: \emph{which entries on a public board carry any evidence about whether their harness advantage is model-specific, and which runs would supply it?}

Call one model running in one harness a \emph{cell}. The comparison above needs four cells: the two models, each in both harnesses. An entry has \emph{square coverage} when it belongs to at least one such set of four recorded pairings. Reading the square's contrast as a model-specific harness advantage further requires the four cells to share versions, budgets and evaluation procedure. Figure~\ref{fig:top20} shows a complete square that fails this test.

A leaderboard's scores suffice to choose between complete systems. Moving a model to another harness needs more: the four scores, their run conditions and an uncertainty estimate. The same holds for any benchmark that ranks configurable systems whose readers swap one component.

\paragraph{Contribution.} We locate the missing comparisons entry by entry, price the runs that would supply them under two reuse policies, and read the contrasts that task-level traces already allow. We separate two failures: a pairing that is missing, and a comparison that exists but is too imprecise to order neighbouring entries. On these two boards the short answer to the title question is no. Nine of the ten newest single-model top-20 entries lack even a mixed comparison, and no top-20 entry passes a basic protocol screen.

\section{Related Work}
\label{sec:related}

\paragraph{The harness changes agent scores.} Crossed studies report score shifts of 10--30 points and model rank reversals across harnesses \citep{harnessvar2026,clawswe,yao2026harnessbench,starace2026gaia,hu2026beyondmodel,li2026rightfit}. Prompt effects vary by model \citep{han2026read}, and on alignment benchmarks the evaluation configuration alone can reverse pairwise safety verdicts \citep{li2026safetyrepro}. Outside coding, rankings also reverse with citation chunk size in attributed generation \citep{wang2026finer} and with self-generated plans in scientific table QA \citep{wangscitarc}. On a sycophancy evaluation, map-reduce moved measured safety in opposite directions for Opus~4.6 and Llama~4 \citep{scaffold04}. Across 50 coding tasks, most paired task-bootstrap intervals for pass-rate differences included zero, while tokens per solved task varied by up to $40\times$ and failure modes differed by harness \citep{harnesssmall}. Repeat-run and subgroup analyses probe further sources of variation \citep{liu2026harnessbuy,arjmandi2026harness}.

\paragraph{Attributing leaderboard scores.} \citet{han2026harness} fit an additive logistic model to the Terminal-Bench~2.0 board and estimate interactions on its largest fully observed block, three harnesses by nine models. \citet{ge2026agentpsychometrics} split agent ability into LLM ability and scaffold ability across boards. \citet{hardy2026reliability}, concurrent with this work, use a Bayesian variance decomposition to show that agent boards rank model-scaffold systems reliably and the underlying models poorly. They trace this to limited scaffold coverage and advise prioritising informative anchors. \citet{liu2026converged} run paired, task-level $2\times2$ interaction tests on SWE-bench cells. We take a narrower, practical step: for two public boards, we check entry by entry which top entries have such a $2\times2$, and we list the runs that would complete one for each.

\paragraph{Reference stacks.} Running every model under one fixed harness is already common: mini-SWE-agent on SWE-bench's bash-only track, and Terminus~2 on Terminal-Bench and on third-party boards \citep{swebashonly,tb2paper,valstb2}. \citet{harnessvar2026} recommend such a locked-harness protocol, and \citet{zhu2026notsingle} argue that comparing models and comparing whole systems are different evaluation goals. A shared harness gives every model a common baseline. A third-party harness's entry gains a contrast only when that harness is also run with a second model.

\paragraph{Classical design.} The mathematics is classical. In an incomplete two-way table, the interaction contrasts that can be estimated correspond to cycles in the bipartite graph of rows and columns \citep{weeks1964connectedness,milliken2009messy}. The same count gives the inconsistency degrees of freedom of a network meta-analysis \citep{lu2006inconsistency,higgins2012consistency,rucker2012graph} and the connectedness condition for rater and test-equating plans \citep{linacre1997judging,kolen2014equating,battauz2013linkage}. Choosing the fewest edges to add so that given edges lie on cycles is a graph augmentation problem \citep{eswaran1976augmentation}. Repeating a common check across blocks \citep{federer1961augmented,bechhofer1981control} and the microarray reference design \citep{kerr2001biostat} are one-factor versions of our runs.

\section{What can four scores tell us?}
\label{sec:attrib}

Let $y_{mh}$ be a model-harness pair's trial-averaged percentage of tasks solved. We work on the percentage-point scale. Contrasts on the logit scale can differ. Write $y_{mh}=\mu+M_m+H_h+I_{mh}+\varepsilon_{mh}$. Given two models $m,m'$ and harnesses $h,h'$, the contrast
\begin{equation}
\Delta_{mh}=y_{mh}-y_{mh'}-y_{m'h}+y_{m'h'} = I_{mh}-I_{mh'}-I_{m'h}+I_{m'h'}+\text{noise}
\label{eq:delta}
\end{equation}
cancels the additive model and harness effects. It measures how the gain from switching harnesses differs between these two models. The reference pair matters: a vendor harness tuned to $m'$ contributes to the contrast just as a harness tuned to $m$ does. An entry can belong to several squares with different answers. Longer cycles also give contrasts \citep{weeks1964connectedness}. They involve more pairings, so we count them separately.

\paragraph{Run conditions.} We call a square \emph{clean} when one evaluation protocol pins each model checkpoint and harness version across its two appearances and fixes the tasks, budget rules and trial-selection policy. A square assembled from separate submissions mixes versions, effort settings and budgets, and a submitter's best-of-several run inflates its cell. The contrast of such a square describes four submitted systems. A model-specific harness effect can be read only from a clean square, and showing that a square is clean requires recorded protocol metadata. Table~\ref{tab:cost} therefore prices both closing a square on paper and running all four cells under one protocol.

Across seven benchmarks on the Holistic Agent Leaderboard \citep{hal2025}, 66 of 304 qualifying within-benchmark model pairs reversed order across scaffolds. For each qualifying pair, the absolute score gap between the two models reached five percentage points on at least two shared scaffolds. A reversal puts opposite models ahead on two such scaffolds.

\section{Auditing two public boards}
\label{sec:audit}

\begin{figure}[t]
\centering
\includegraphics[width=\linewidth]{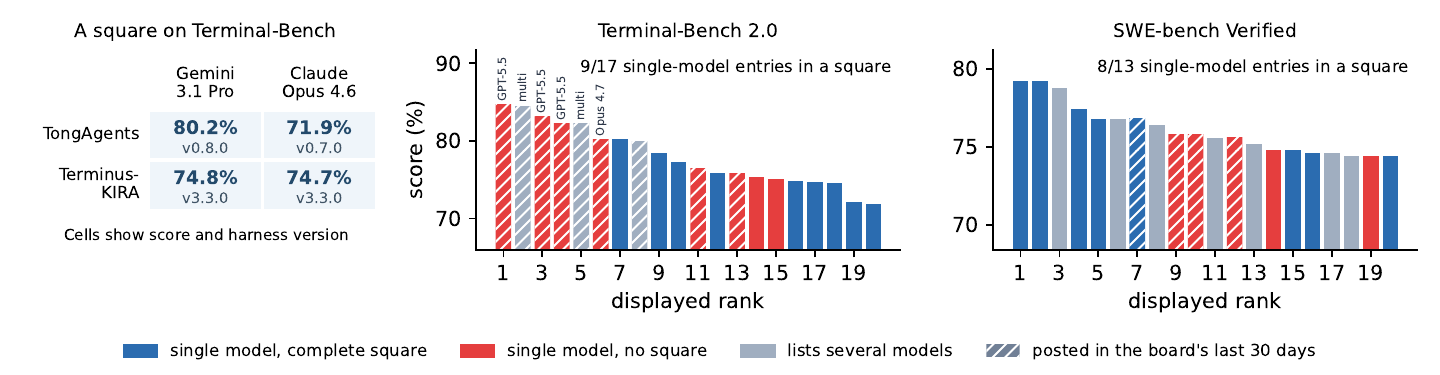}
\caption{\textbf{A complete square can mix harness versions.} Left: TongAgents changes version across models. Right: scores ordered by displayed rank, coloured by square coverage. Hatching marks entries posted in the final 30 days of each board.}
\label{fig:top20}
\end{figure}

\paragraph{Data.} We froze two boards: Terminal-Bench~2.0 as archived on 2026-08-26 (142 rows, newest entry dated 2026-05-15), and SWE-bench Verified as served on 2026-10-13 with all agents shown (180 rows). By default that site shows only its bash-only track. Harness and model names are merged only through an explicit table (Appendix~\ref{app:data}). Entries whose metadata list several models stay in the ranking but cannot be placed in a square. Table~\ref{tab:audit} summarises both boards, and Figure~\ref{fig:top20} shows each top~20.

\begin{table}[t]
\centering\small
\caption{\textbf{Square coverage on the two boards.} Counts use conservative model and harness labels (Appendix~\ref{app:data}). Brackets give sensitivity to label matching. A complete square records four pairings. Cycle rank counts independent cycles over the whole board.}
\label{tab:audit}
\begin{tabular}{@{}lcc@{}}
\toprule
 & Terminal-Bench 2.0 & SWE-bench Verified \\
\midrule
Rows (single-model) & 142 (134) & 180 (132) \\
Harnesses / models & 39 / 46 & 49 / 78 \\
Largest reference harness & Terminus 2, 33 models & mini-SWE-agent, 42 models \\
Cycle rank (independent contrasts) & 55 & 13 [8, 16] \\
\midrule
Top 20: listing several models & 3 & 7 \\
Top 20: single-model, in a square & \textbf{9 / 17} & \textbf{8 / 13} [4, 8] \\
\quad square within 30 days & 6 / 17 & 3 / 13 \\
\quad also consistent recorded harness versions & 0 / 17 & 0 / 13 \\
Top 20: single-model, on any cycle & 12 / 17 & 8 / 13 \\
Top 20, posted $\ge$30 days before the last entry & 9 / 11 & 7 / 9 \\
Top 20, posted within 30 days of the last entry & \textbf{0 / 6} & \textbf{1 / 4} \\
\bottomrule
\end{tabular}
\end{table}

\emph{The gaps are in the newest entries.} A new entry closes a square on arrival only if the other three cells already exist. Otherwise it waits for later submissions. On Terminal-Bench, none of the six single-model top-20 entries from the final 30 days has a square, against 9 of 11 older ones. The split holds at 14 days (0/5 against 9/12) and at 60 days (0/6 against 9/11). Nineteen entries share the date May~14. On SWE-bench Verified the split is 1/4 against 7/9 at all three windows. Some lag is expected on any growing board, since partner runs arrive later. A pause in submissions keeps it in place. Neither board added an entry in the months before our snapshots, so these gaps stayed open.

\emph{Shared evidence.} Four of nine covered Terminal-Bench entries share just one square, formed by TongAgents and Terminus-KIRA. None of the nine needs a Terminus~2 run. On SWE-bench Verified, six of eight covered entries need mini-SWE-agent runs. Three other top-20 mini-SWE-agent entries have no second harness for their model. Appendix~\ref{app:data} gives the number of available squares per entry.

\emph{Multi-model entries.} Three Terminal-Bench and seven SWE-bench top-20 entries list multiple models. The latter span ranks 3--18 and scores of 74.4--78.8\%, within a top-20 range of 74.4--79.2\%. For these entries the complete system is the right unit of comparison. A single-model companion run, where the system allows one, answers a different question.

\begin{figure}[t]
\centering
\includegraphics[width=\linewidth]{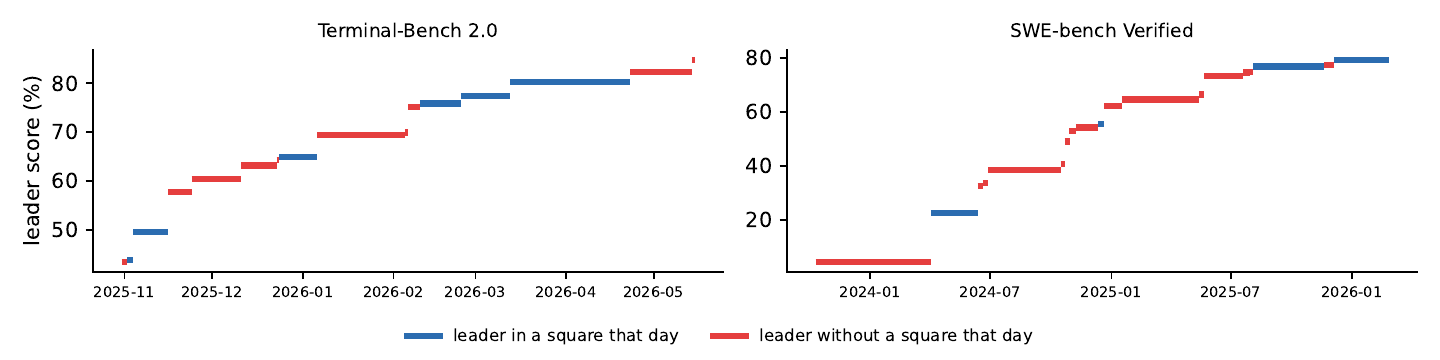}
\caption{\textbf{Square coverage of the highest-scoring single-model entry.} Each panel follows the board as it stood that day.}
\label{fig:timeline}
\end{figure}

\paragraph{Over time.} We replay dated submissions assuming posted entries persist (Table~\ref{tab:time}, Figure~\ref{fig:timeline}). At most 6 of 16 single-model Terminal-Bench entries that debuted at rank one already had a square. On SWE-bench Verified the count was at most 4 of 19. Among top-10 entrants that lacked a square on arrival and later acquired one, the median wait was 3 and 71 days, respectively. On SWE-bench, only 35 of 69 single-model top-10 entrants had a square by the snapshot.

\begin{table}[t]
\centering\small
\caption{\textbf{Square coverage over time.} $^\dagger$The lower bound uses only partners posted on earlier days. The upper bound includes same-day partners. $^*$The range starts when ten single-model entries exist and varies the end date (last entry or snapshot) and the treatment of multi-model leaders (uncovered or skipped).}
\label{tab:time}
\begin{tabular}{@{}lcc@{}}
\toprule
 & Terminal-Bench 2.0 & SWE-bench Verified \\
\midrule
Entries replayed & 2025-10-31 -- 2026-05-15 & 2023-10-10 -- 2026-02-26 \\
New leaders (single-model, \#1 on arrival) & 16 & 19 \\
\quad in a square on arrival$^\dagger$ & 4--6 & 3--4 \\
\quad in a square by the snapshot & 10 & 9 \\
Days the reigning leader had a square$^*$ & 31--51\% & 22--50\% \\
New top-10 entries in a square on arrival$^\dagger$ & 12--27 / 66 & 12--19 / 69 \\
\quad in a square by the snapshot & 49 / 66 & 35 / 69 \\
Median wait for the others (days) & 3 & 71 \\
\bottomrule
\end{tabular}
\end{table}

\paragraph{What the available contrasts show.} Three SWE-bench frontier squares give contrasts within 1.6 points of zero (paired standard errors 1.7--2.1), but their rows mix reasoning efforts or model checkpoints. Three EPAM AI/Run comparisons give $-19.0$, $-9.4$ and $+6.4$ points against different references, from cells up to fourteen months apart. For each repeated pairing we use the highest displayed score. Archived Terminal-Bench traces give task-paired estimates as well, and Appendix~\ref{app:contrasts} lists every pairing with its provenance. All of these squares mix protocols, so their standard errors cover task-sampling noise around the four submitted systems and do not include the bias from protocol differences.

Treating displayed harness versions as distinct harnesses cuts Terminal-Bench coverage from 9 to 5 of 17 top entries. A board that keeps version and budget metadata lets readers run that check themselves.

\section{Closing the gap}
\label{sec:close}

We price two designs. \emph{Reuse} treats submitted cells as available and buys missing pairings until each single-model target has a square. \emph{Fresh} buys every cell used in a target square under one maintainer protocol and shares compatible cells across targets. One run here means evaluating one model-harness combination on the benchmark. Trials per task are budgeted separately. The integer programs minimize distinct combinations subject to vendor restrictions on which harness can run which model (Appendix~\ref{app:solver}).

\begin{table}[t]
\centering\small
\caption{\textbf{Runs needed for square coverage or a clean evaluation.} Reuse rows count new combinations alongside historical scores. Fresh runs include the target itself and every comparator. Minima use firm vendor locks. Stricter Terminal-Bench locks raise the top-20 reuse minimum to six. All rows assume the chosen configurations can still be run.}
\label{tab:cost}
\begin{tabular}{@{}lcc@{}}
\toprule
 & Terminal-Bench 2.0 & SWE-bench Verified \\
\midrule
Minimum, top 10 & 3 & 2 \\
Minimum, top 20 & \textbf{5} & \textbf{3} \\
Minimum, top 30 & 8 & 6 \\
One fixed reference pair, top 20 & 8 & 5 \\
Full reference design, all entries & 40 & 60 \\
\midrule
All-fresh minimum, top 20 & \textbf{28} & \textbf{20} \\
\bottomrule
\end{tabular}
\end{table}

Five Terminal-Bench runs suffice. With all tested locks, one six-run plan uses Codelia with GPT-5-mini, Meta-Harness and NexAU-AHE with Claude Opus~4.7 and 4.6 respectively, Simple Codex with GPT-5.5 and GPT-5-Codex, and WOZCODE with Claude Opus~4.6. On SWE-bench three additions supply second harnesses for models seen only in mini-SWE-agent. A clean top-20 evaluation requires 28 combinations on Terminal-Bench and 20 on SWE-bench under either lock scenario.

\paragraph{Who should run them.} Maintainers can publish a common protocol and accept a reproducible second-model run at submission time, before a board freezes. A submitter can supply a pinned container when maintainers lack access. Record the model checkpoint, harness commit, budget, task-level scores and all trials. Flag private or discontinued configurations as unevaluated. Appendix~\ref{app:solver} translates these design costs into task attempts and gives one recorded dollar cost.

\paragraph{What a completed square can detect.} For each task $t$, compute $d_t=y_{mh,t}-y_{mh',t}-y_{m'h,t}+y_{m'h',t}$ and average over the shared tasks \citep{liu2026converged}. This preserves the covariance across cells when estimating uncertainty. Across four archived Terminal-Bench blocks (88--89 tasks), the median standard errors from independent-cell and task-paired calculations are 9.8 and 6.0 points for a single trial, and 8.4 and 4.0 for up to five trials.

For inference to a population of tasks like these, task sampling contributes uncertainty even with unlimited trials. Fitting $\mathrm{SE}^2(k)=a+b/k$ to the one- and five-trial estimates gives a floor of about 3.4 points, or roughly 9.5 points for 80\% power in a two-sided 5\% test, a paired minimum detectable effect \citep{zhuang2026pairedmde}. The fit predicts a three-trial SE of 4.43 points. The observed median is 4.38 on the same blocks (Appendix~\ref{app:contrasts}). For a claim restricted to these exact tasks, additional trials reduce rerun uncertainty without a task-sampling floor. On SWE-bench the single-run frontier estimates give 80\%-power thresholds of 5--6 points. These exceed all adjacent top-20 score gaps in the snapshots. Report the estimand, repetitions and paired uncertainty beside each comparison.

\section{What this means for leaderboards}
\label{sec:takeaway}

A leaderboard answers one question well: which complete system scored highest. Many readers ask a second one, whether a model would keep its lead in their own harness. On both boards, most of the newest entries hold no evidence for that second question, and the older evidence mixes run conditions. The missing evidence is cheap to add. Five added runs on Terminal-Bench (six under stricter vendor locks) and three on SWE-bench Verified would give every single-model top-20 entry a square. A clean square for each needs 28 fresh runs on Terminal-Bench and 20 on SWE-bench, each board under its own protocol. Both counts assume those configurations can still be run. The coverage check needs only a board's model and harness labels, so it can be applied to boards for web, tool-use and research agents. A board that records versions and budgets, and accepts a second-model run at submission, keeps both checks possible after it stops updating.

\section{Limitations}
\label{sec:limits}

Coverage depends on how model and harness labels are matched (the brackets in Table~\ref{tab:audit}). Board records can omit removed submissions, protocol details and undisclosed model routing, and Terminal-Bench dates are batched. The recent groups are small, six and four entries. A clean square still combines a harness's design with its tuning for particular vendor models. Detection thresholds depend on task count, task mix and run variance.

\bibliographystyle{plainnat}
\bibliography{refs}

\appendix

\section{Data, label matching and sensitivity}
\label{app:data}

\textbf{Sources.} Terminal-Bench~2.0: \url{https://web.archive.org/web/20260826113700/https://www.tbench.ai/leaderboard/terminal-bench/2.0} (142 rows). An earlier snapshot (2026-05-19, 143 rows) differs only by two rows, one of them a then-leading Claude Opus~4.7 entry. In that snapshot 7 of 16 single-model top-20 entries have a square, including none of the three in its top six. SWE-bench Verified: the leaderboard data served by swebench.com on 2026-10-13 with all agents shown. Frozen copies with SHA-256 hashes ship in the artifact.

\textbf{Protocol metadata.} For each displayed target we fix its own submission and allow any archived submission for the other three cells. We first require the four dates to span at most 30 calendar days (inclusive). We then require a specific identical version string for each harness across its two models. Absent versions and floating labels such as \texttt{stable} fail this screen. Neither snapshot records comparable budgets across every cell. A zero in the version-screen row of Table~\ref{tab:audit} therefore describes what the public metadata can certify under this rule. A fully documented prospective experiment could still use the same protocol across a longer interval.

\textbf{Multiplicity and recency.} Of the 17 single-model top-20 entries on Terminal-Bench, eight have no square, four have one, one has two, two have three, one has six and one has nine. On SWE-bench, five of 13 have none, five have one, two have two, and one has four. Counts are per displayed entry under conservative matching. Distinct entries can occupy the same canonical cell. Over each entire board, the recent/older split at 30 days is 2/19 versus 92/115 for Terminal-Bench and 2/13 versus 38/119 for SWE-bench. The smaller groups in the top-20 analysis do not support a general rule about recency.

\textbf{Matching rules.} \emph{Raw}: labels as displayed. \emph{Conservative} (main text): case, whitespace and punctuation folding, an explicit table of spelling variants (e.g.\ ``Forge Code''/``ForgeCode''), and, on SWE-bench Verified, merging of displayed reasoning-effort variants of the same model when the board lists them as separate rows (e.g.\ Claude Opus~4.5 high and medium) and of two Kimi K2 checkpoints. The effort merge is not applied to models that appear only with a single effort label (e.g.\ Gemini~3 Flash (high)). Keeping effort variants separate leaves 5 of 13 SWE-bench Verified entries in a square, and raw labels give 4. \emph{Liberal}: also merges harness versions and model date suffixes. \emph{Versioned}: each displayed harness version is a separate harness.

\begin{table}[h]
\centering\small
\caption{Sensitivity to label matching. Entries with at least one complete square in the single-model top~20, minimum added pairings (reuse), and whole-board cycle rank.}
\setlength{\tabcolsep}{4pt}\footnotesize
\begin{tabular}{@{}lcccccc@{}}
\toprule
 & \multicolumn{3}{c}{Terminal-Bench 2.0} & \multicolumn{3}{c}{SWE-bench Verified} \\
Rule & In square & Runs & Cycle rank & In square & Runs & Cycle rank \\
\midrule
Raw & 8 / 17 & 6 & 54 & 4 / 13 & 7 & 8 \\
Conservative & 9 / 17 & 5 & 55 & 8 / 13 & 3 & 13 \\
Liberal & 9 / 17 & 5 & 55 & 8 / 13 & 3 & 16 \\
Versioned & 5 / 17 & 8 & 47 & 8 / 13 & 3 & 13 \\
\bottomrule
\end{tabular}
\end{table}

\section{Minimum-run solver and vendor locks}
\label{app:solver}

Candidate runs are all (harness, model) cells not on the board whose identities are disclosed. \textbf{Vendor locks} are our assumptions, in two tiers. Firm: Codex CLI and Codex to OpenAI models, Gemini CLI to Google, Grok Build to xAI. Uncertain: Claude Code (the board shows it with MiniMax and GLM models through Crux), WOZCODE (a Claude Code plugin), Simple Codex, Grok CLI, ``Tools'' and Amazon Nova Premier. For the $2\times2$ criterion, binary variables over candidate runs and witness squares require every target entry to lie in a complete $2\times2$ after the additions. We solve with \texttt{scipy.optimize.milp} and verify every target afterwards. For the weaker on-a-cycle criterion, cut constraints enforce two-edge-connectivity for each target. The top-20 optima were re-derived with an independent implementation. Optimal sets are not unique. The fixed-reference-pair row of Table~\ref{tab:cost} searches all (reference harness, reference model) pairs and adds only missing cells for targets without a square, reusing existing cells under the same rule as the minimum (an optimal pair is Terminus~2 with GPT-5.2 on Terminal-Bench and OpenHands with Qwen3-Coder-480B on SWE-bench Verified).

\paragraph{All-fresh design.} Each of the 17 distinct target cells on Terminal-Bench and 12 on SWE-bench must be rerun. The selected squares share cells. The minimum additional comparator counts are 11 and 8. We standardize a configuration per canonical pair, including the two SWE-bench rows that collapse to one cell. For a lower bound, collapse all non-target models to one model and all non-target harnesses to one harness, allow every pairing, and give their mutual cell for free. Any target square still retains two distinct models and two distinct harnesses after this contraction. The relaxed integer program requires 11 and 8 added cells. In the original design, feasible sets attain both bounds under each lock scenario. These totals price a new experiment on standardized configurations. Exact reproduction of two different historical variants could require additional runs.

\paragraph{Execution budget.} Three Terminal-Bench submissions link public artifacts: \href{https://github.com/china-qijizhifeng/agentic-harness-engineering}{NexAU-AHE}, \href{https://github.com/stanford-iris-lab/meta-harness-tbench2-artifact}{Meta-Harness} and the \href{https://github.com/WithWoz/wozcode-plugin}{WOZCODE plugin}. Of these, only Meta-Harness records a specific harness version in the board snapshot. Checkpoint access and cross-provider compatibility still need to be established. At five trials per task, the two clean designs require 12,460 and 50,000 task attempts, respectively, before retries. As a historical cost example, the archived Meta-Harness/Claude Opus~4.6 traces report \$915.73 across all 445 attempts on 89 Terminal-Bench tasks. This is one cell's reported model cost. The boards supply too little information to price all proposed combinations or their sandbox compute.

\section{Observed contrasts and uncertainty}
\label{app:contrasts}

Table~\ref{tab:observed} lists every distinct reference choice we could score, with no selection by sign or size. Each estimate uses the same tasks in its four cells. With harnesses $A,B$ and models $1,2$ in the displayed order, the sign convention is $(A_1-B_1)-(A_2-B_2)$. Standard errors describe variation across tasks. All values are percentage points.

\begin{table}[h]
\centering\small
\caption{Observed task-paired contrasts. Terminal-Bench uses archived trace names and up to five trials per cell and task. SWE-bench uses single runs on 500 tasks. Repeated submissions use the highest displayed score in that canonical cell. A dash marks unavailable per-task results.}
\label{tab:observed}
\begin{tabular}{@{}llrr@{}}
\toprule
Harnesses $A,B$ & Models $1,2$ & $\hat\Delta$ & SE \\
\midrule
\multicolumn{4}{@{}l}{\emph{Terminal-Bench trace archive}} \\
CodeBrain-1, SageAgent & Gemini 3 Pro, GPT-5.3-Codex & $+5.34$ & 4.16 \\
Droid, Mux & Opus 4.6, GPT-5.3-Codex & $+1.57$ & 4.06 \\
Droid, Terminus 2 & Opus 4.6, GPT-5.3-Codex & $-4.72$ & 4.03 \\
Mux, Terminus 2 & Opus 4.6, GPT-5.3-Codex & $-6.29$ & 3.82 \\
\midrule
\multicolumn{4}{@{}l}{\emph{SWE-bench Verified: top-20 entry in square}} \\
Sonar, mini-SWE-agent & Opus 4.5, Sonnet 4.5 & $-1.0$ & 1.7 \\
live-SWE-agent, mini-SWE-agent & Opus 4.5, Gemini 3 Pro & $-0.8$ & 1.7 \\
Lingxi, OpenHands & Sonnet 4, Kimi K2 & $-1.6$ & 2.1 \\
EPAM AI/Run, SWE-agent & Sonnet 4, Sonnet 3.5 & $-19.0$ & 2.9 \\
EPAM AI/Run, Tools & Sonnet 4, Sonnet 3.5 & $-9.4$ & 2.4 \\
EPAM AI/Run, SWE-agent & Sonnet 4, GPT-4o & $+6.4$ & 2.6 \\
EPAM AI/Run, mini-SWE-agent & Sonnet 4, GPT-4o & --- & --- \\
\bottomrule
\end{tabular}
\end{table}

\textbf{Trace and submission provenance.} The CodeBrain-1 square has 88 shared scored tasks. We retain the archive's CodeBrain-1 label because the public board lists CodeBrain-1.5. The remaining Terminal-Bench rows share 89 tasks and two models, so only two of those three contrasts are linearly independent. Dated runs for Droid/Opus and Mux/Opus, for example, come from January and February 2026, respectively. SWE-bench's Sonar square spans November 2025 to February 2026. In the live-SWE square, mini-SWE-agent changes from v2.0.0 on Opus to v1.15.0 on Gemini. Live-SWE records medium effort on Opus and mini-SWE records high. Lingxi and OpenHands report September and July Kimi K2 previews. The earliest cell in the EPAM/SWE-agent Sonnet square is dated June 2024 and the latest August 2025. The diagnostic output lists the source row, dates, model IDs and available version and effort fields for all four SWE cells in every row.

\textbf{Dates of the archived cells.} Table~\ref{tab:dates} gives dates in the same order as Table~\ref{tab:observed}, so readers can recover the calendar span for their selected reference pair. SWE-bench dates are submission dates. Terminal-Bench dates are ranges from dated job labels in 2026. The Terminus~2 Codex job label contains no date. The trace extract carries harness names and model IDs but no separate stable harness-version field.

\begin{table}[h]
\centering\small
\caption{Dates for the four cells in each contrast. SWE-bench dates use year-month-day. Terminal-Bench job dates use month/day in 2026. Rows follow Table~\ref{tab:observed}.}
\label{tab:dates}
\begin{tabular}{@{}lcccc@{}}
\toprule
Harness or comparator pair & $A_1$ & $B_1$ & $A_2$ & $B_2$ \\
\midrule
CodeBrain-1 / SageAgent & 1/31--2/05 & 1/23--2/12 & 2/08--2/09 & 3/04--3/08 \\
Droid / Mux & 1/29--1/30 & 2/09--2/10 & 2/16--2/22 & 2/11--2/12 \\
Droid / Terminus 2 & 1/29--1/30 & 2/05 & 2/16--2/22 & unknown \\
Mux / Terminus 2 & 2/09--2/10 & 2/05 & 2/11--2/12 & unknown \\
\midrule
Sonar / mini & 25-12-05 & 26-02-17 & 25-11-03 & 26-02-17 \\
live-SWE / mini & 25-12-15 & 26-02-17 & 25-11-20 & 25-11-18 \\
Lingxi / OpenHands & 25-07-20 & 25-05-24 & 25-10-14 & 25-07-16 \\
EPAM / SWE-agent (Sonnet 3.5) & 25-08-04 & 25-05-22 & 25-02-28 & 24-06-20 \\
EPAM / Tools & 25-08-04 & 25-05-22 & 25-02-28 & 24-10-22 \\
EPAM / SWE-agent (GPT-4o) & 25-08-04 & 25-05-22 & 24-10-16 & 24-07-28 \\
EPAM / mini & 25-08-04 & 25-07-26 & 24-10-16 & 25-07-20 \\
\bottomrule
\end{tabular}
\end{table}

\textbf{Trial sensitivity.} We compute the paired SE as the sample standard deviation of task contrasts divided by the square root of the shared task count. Using the first one, three and five available scored trials per task gives median SEs of 6.017, 4.380 and 4.044 points across the four archived squares. Solving $\mathrm{SE}^2(k)=a+b/k$ from the unrounded one- and five-trial summaries gives $\sqrt{a}=3.375$ points. The implied population-of-tasks threshold is $(1.96+0.84)\sqrt{a}=9.45$ points. The three-trial check uses the same tasks and overlapping runs and checks interpolation within those blocks. For the observed finite task set, the task mean is the estimand and variability across tasks does not itself contribute a sampling-error floor.

\end{document}